\documentclass[10pt,twocolumn,letterpaper]{article}

\makeatletter

\usepackage{times}
\usepackage{xspace}
\usepackage[dvipsnames]{xcolor}
\usepackage{graphicx}
\usepackage{amsmath}
\usepackage{amssymb}
\usepackage{booktabs}
\usepackage[numbers,sort&compress]{natbib}
\usepackage{etoolbox}
\usepackage[format=plain,labelformat=simple,labelsep=period,font=small,compatibility=false]{caption}
\usepackage[font=footnotesize,skip=3pt,subrefformat=parens]{subcaption}
\usepackage[hyphens]{url}

\font\elvbf = ptmb scaled 1100
\font\tenbf = ptmb scaled 1000

\def\@maketitle{%
   \newpage
   \null
   \vskip -.1in
   \begin{center}
      {\Large \bf \@title \par}
      \vspace*{10pt}
      {\large
        \lineskip .3em
        \begin{tabular}[t]{c}\@author\end{tabular}
        \par}
      \vspace*{6pt}
   \end{center}
}

\def\abstract{%
   \centerline{\large\bf Abstract}%
   \vspace*{8pt}\noindent%
   \it\ignorespaces%
}

\def\papersection{\@startsection{section}{1}{\z@}{-10pt plus -2pt minus -2pt}{7pt}{\large\bf}}
\def\paperssect#1{\papersection*{#1}}
\def\papersect#1{\papersection{\texorpdfstring{\hskip -1em.~}{}#1}}
\def\section{\@ifstar\paperssect\papersect}

\def\papersubsection{\@startsection{subsection}{2}{\z@}{-8pt plus -2pt minus -2pt}{5pt}{\elvbf}}
\def\paperssubsect#1{\papersubsection*{#1}}
\def\papersubsect#1{\papersubsection{\texorpdfstring{\hskip -1em.~}{}#1}}
\def\subsection{\@ifstar\paperssubsect\papersubsect}

\def\papersubsubsection{\@startsection{subsubsection}{3}{\z@}{-6pt plus -2pt minus -2pt}{3pt}{\tenbf}}
\def\paperssubsubsect#1{\papersubsubsection*{#1}}
\def\papersubsubsect#1{\papersubsubsection{\texorpdfstring{\hskip -1em.~}{}#1}}
\def\subsubsection{\@ifstar\paperssubsubsect\papersubsubsect}

\DeclareRobustCommand\onedot{\futurelet\@let@token\@onedot}
\def\@onedot{\ifx\@let@token.\else.\null\fi\xspace}
\def\eg{\emph{e.g}\onedot}

\def\etal{\emph{et al}\onedot}

\let\titleold\title
\renewcommand{\title}[1]{\titleold{#1}\newcommand{\thetitle}{#1}}
\def\maketitlesupplementary{%
   \newpage
   \twocolumn[\centering\Large\textbf{\thetitle}\\\vspace{0.5em}Supplementary Material\\\vspace{1.0em}]%
}

\IfFileExists{cleveref.sty}{\AtEndPreamble{%
    \usepackage[capitalize]{cleveref}
    \crefname{section}{Sec.}{Secs.}
    \Crefname{section}{Section}{Sections}
    \Crefname{table}{Table}{Tables}
    \crefname{table}{Tab.}{Tabs.}
}}{}
\IfFileExists{enumitem.sty}{%
  \usepackage[shortlabels,inline]{enumitem}
  \setlist[itemize]{noitemsep,leftmargin=*,topsep=0em}
  \setlist[enumerate]{noitemsep,leftmargin=*,topsep=0em}}{}

\makeatother

\usepackage[T1]{fontenc}   
\usepackage{array,tabularx}
\usepackage{multirow}
\usepackage{colortbl}

\definecolor{linkblue}{rgb}{0.21,0.49,0.74}
\usepackage[pagebackref,breaklinks,colorlinks,allcolors=linkblue]{hyperref}

\title{Forget Not the ``Not'':\\Tracing and Boosting Negation in Unified Multimodal Models}

\author{%
Jiyoon Kim$^{1}$\quad Junha Park$^{1}$\quad Jaehui Hwang$^{2}$\quad Songkuk Kim$^{1,*}$\quad Jong-Seok Lee$^{1,*}$\\[2pt]
$^{1}$Yonsei University\qquad $^{2}$NAVER AI Lab\\[2pt]
{\tt\small \{ji-yoon.kim,jong-seok.lee\}@yonsei.ac.kr}
}

\begin{document}
\maketitle
{\renewcommand{\thefootnote}{\fnsymbol{footnote}}\footnotetext[1]{Corresponding authors.}}
\begin{abstract}
Unified multimodal models (UMMs) generate images with a large language model, yet they still ignore negation: asked for ``a woman \textit{without} sunglasses,'' they often draw the sunglasses. We analyze why UMMs fail on negation by tracing the negation cue (\textit{not}, \textit{no}, \textit{without}) through their language backbone. To this end, we introduce a contribution score that traces an MLP neuron back to the value vector of each prompt token, and apply it to three UMMs, LANCE-3B, Show-o2-7B, and Ovis-U1-3B. \textbf{Negation turns out to be stored in a small set of MLP neurons at the sentence embedding token}: only 14 of about 400K neurons (0.004\%) in LANCE-3B. Moreover, \textbf{a single early-layer neuron reads the negation cue directly}, ranking it first among all prompt tokens in 96--100\% of negated prompts. Yet this negation signal fades in later layers, so we ask whether strengthening the negation cue helps deliver the negation to the generated image: \textbf{amplifying the negation cue's value vector at a single layer, without any training, improves negation success in all three UMMs}. Negation in UMMs is read, but not delivered strongly enough to the generator.
\end{abstract}

\section{Introduction}
\label{sec:intro}
\begin{figure*}[t]
\centering
\includegraphics[width=0.88\textwidth]{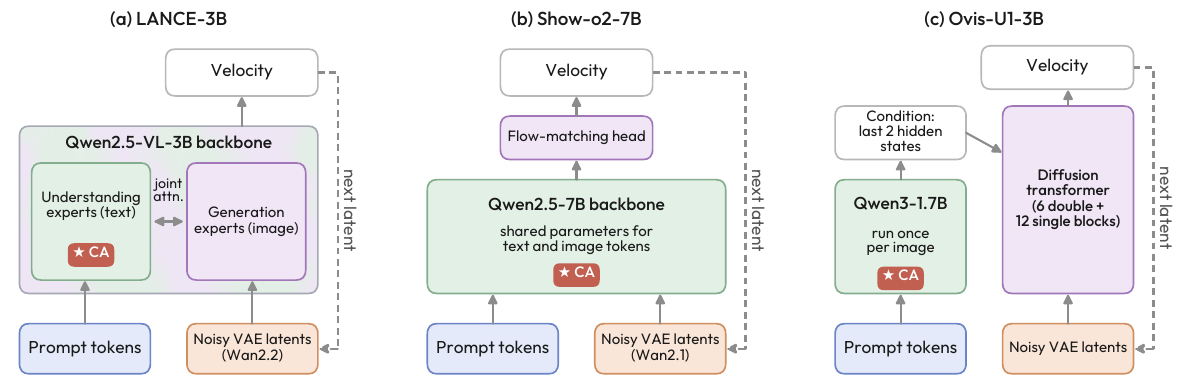}
\caption{\textbf{Image-generation paths of the three models.} CA marks where cue amplification (Sec.~\ref{sec:cue-amplification}) scales the negation cue's value vectors. (a) In LANCE-3B, inside a Qwen2.5-VL-3B backbone, text tokens are processed by the understanding expert and image tokens by the generation expert, and the two paths interact only through shared self-attention over all tokens (joint attn.). (b) In Show-o2-7B, a Qwen2.5-7B backbone processes text and image tokens with the same parameters, and a flow-matching head predicts the velocity. (c) In Ovis-U1-3B, Qwen3-1.7B reads the prompt once and turns its last two hidden states into the condition, and a separate diffusion transformer denoises the latent at every step.}
\label{fig:architectures}
\end{figure*}
Text-to-image models~\cite{ldm,sdxl,sd3,flux} routinely fail on negated prompts (\eg, ``a woman \emph{without} sunglasses''). Existing methods handle negation by suppressing the negated target~\cite{suppresseot,negate,dero} or by steering away from a separately supplied negative prompt~\cite{perpneg,nag,vsf}. They focus on what has to be removed, and leave open how the negation itself is carried inside the model. Other studies attribute the failure to the scarcity of negation in image--text training data and fine-tune models on negated captions~\cite{negationclip,negbench,conclip,tngclip}.

Unified multimodal models (UMMs)~\cite{transfusion,showo2,bagel,lance,ovisu1,omnigen2} generate images with a large language model (LLM), yet they inherit the same failure. Fine-tuning is not an easy remedy here: the LLM is shared by understanding and generation, and fine-tuning it can degrade its other capabilities~\cite{lmfusion,zhai2024forgetting}; several UMMs keep their LLMs frozen for this reason~\cite{metaquery,blip3o}. Negation has been analyzed inside LLMs~\cite{zhou2026negation,yoon2026factneg}, but only for its effect on next-token prediction, not in UMMs, whose LLMs are coupled with an image generator and trained with both text and image-generation objectives.

Looking at the text representations that UMMs pass to image generation, we find that the negation does reach the representation of the negated target token (Sec.~\ref{sec:carrier}), yet the generated image still shows the negated target. To understand why generation still fails, we follow the negation step by step: whether UMMs read the negation and, if so, when they write the negation information. To this end, we trace the token that expresses the negation, the \emph{negation cue} (\texttt{without}, \texttt{not}, \texttt{no}), through the language backbone of three representative UMMs, LANCE-3B~\cite{lance}, Show-o2-7B~\cite{showo2}, and Ovis-U1-3B~\cite{ovisu1}.

Our first question is whether the negation signal exists inside the model. Since attention moves information between tokens while the MLP stores it in its hidden neurons~\cite{elhage2021,geva2021,meng2022,geva2023}, we examine the MLP neurons. At the sentence embedding token, which every prompt contains and which attends to the whole prompt context, we find that negation is present in only a very small set of MLP gate neurons~\cite{swiglu}, which separate negated from affirmative prompts; we call them \textbf{negation-storing neurons (NSNs)} (Sec.~\ref{sec:analysis}).

Having found the neurons that store negation, we then ask \emph{when} the negation cue writes the negation signal into them. To answer this, we trace each NSN back to the value vectors of the prompt tokens, using a contribution score of how much each token's value vector contributes to the NSN. We find that some NSNs read the negation directly from the negation cue: they rank the negation cue first among all prompt tokens. We call them \textbf{cue-reading neurons (CRNs)}. Most CRNs lie in early layers, while NSNs in later layers no longer point to the negation cue (Sec.~\ref{sec:trace-cue}).

The negation cue thus writes the negation signal mostly at early layers, but this signal fades in later layers. We therefore ask whether reminding the model of the negation once more, before it fades, helps generation. To this end, we amplify the negation cue's value vector at a single layer at or after the layer where the CRN is found, without training. This intervention improves negation success by 12 to 37 percentage points across the three models (Sec.~\ref{sec:cue-amplification}). Together, these findings suggest that negation in UMMs is read but not delivered strongly enough to the generator.

Our contributions are as follows:
\begin{itemize}
\item To our knowledge, we present the first analysis of how negation is carried inside UMMs, and show that it is stored in a small set of MLP neurons, the NSNs.
\item We identify CRNs, NSNs that read the negation directly from the negation cue, and show that they lie mostly in early layers.
\item We show that amplifying the negation cue's value vector at a single layer, without training, improves negated image generation in all three UMMs.
\end{itemize}

\section{Related Work}
\label{sec:related}

\subsection{Unified multimodal models}
\label{sec:related-umm}

UMMs combine visual understanding and image generation in one system~\cite{ummsurvey}. We group them into three categories by how the language model and the image generator are coupled.

\emph{Shared-backbone unified models} process text and image tokens with the same transformer parameters, attaching only modality-specific input and output modules. Transfusion trains a single transformer with a next-token prediction loss on text and a diffusion loss on image latents~\cite{transfusion}, JanusFlow predicts rectified-flow velocities with the language model~\cite{janusflow}, and Show-o2 processes text tokens and VAE latents in the same language model and attaches a flow-matching head next to the language head to predict the velocity of the latents~\cite{showo2}.

\emph{Expert-decoupled unified models} also place text and image tokens in one sequence, where all tokens attend to each other through shared self-attention. Apart from attention, however, each layer has two sets of weights, one for understanding and one for generation, covering the feed-forward network, the attention projections, and the normalization layers. BAGEL~\cite{bagel} and LANCE~\cite{lance} follow this design. Text tokens use the understanding weights and image tokens use the generation weights, so image tokens read the text only through attention.

\emph{MLLM-conditioned generation models} pass the representations of a multimodal language model to a separate image generation module. Ovis-U1 conditions a diffusion transformer on the hidden states of a Qwen3 language model~\cite{ovisu1}, InternVL-U attaches an MMDiT-based generation head conditioned on the hidden states of its MLLM~\cite{internvlu}, and OmniGen2 feeds the hidden states of a Qwen2.5-VL model to a diffusion decoder~\cite{omnigen2}. Here the noisy image latents never pass through the language model: it reads the prompt once, and the separate generation module carries out all denoising steps.

We analyze one model from each category: Show-o2-7B, LANCE-3B, and Ovis-U1-3B.

\subsection{Negation in text-to-image diffusion models and vision-language models}
\label{sec:related-negation}
Negation has been studied in text-to-image diffusion models such as Stable Diffusion~\cite{ldm,sdxl,sd3} and FLUX~\cite{flux}, and in vision-language encoders such as CLIP~\cite{clip}. To our knowledge, no prior work analyzes or addresses negation in UMMs, which couple a language model with an image generator. Throughout the paper, for a prompt of the form ``A \emph{without} B'', we call the negated object or attribute B the \emph{target}, and the word that expresses the negation, such as \texttt{without}, \texttt{not}, or \texttt{no}, the \emph{negation cue}.

\paragraph{Negated-target suppression.}
SuppressEOT~\cite{suppresseot} suppresses the negated target's information in both the target token and the end-of-text tokens by regularizing their embeddings and optimizing the text embedding at inference time. However, it relies on U-Net-specific interventions, which limits its use across different diffusion backbones~\cite{dero}. NEGATE~\cite{negate} separates a negated prompt into affirmed concepts, negated concepts, and their scope, and suppresses the negated concepts during classifier-free guidance. However, it requires an additional forward pass for the negated concepts at every sampling step, which increases the inference cost. DeRO~\cite{dero} removes target-related semantics from the text embedding of the context through subspace decomposition.

\paragraph{Auxiliary-prompt guidance.}
There are also studies that build additional semantic representations beyond the negated sentence. DeRO~\cite{dero} constructs two sets of auxiliary prompts, one describing the content to be preserved and the other describing the target to be removed, and separates them by bidirectional SVD of the text embedding. However, these auxiliary prompts are generated by an LLM through multiple rounds of candidate generation and selection for every prompt, which adds the cost of running an external model. Negative-prompt guidance~\cite{perpneg,nag,vsf} instead steers generation away from a separately supplied negative prompt, analogously to classifier-free guidance~\cite{cfg}. This differs from the linguistic negation we study, in which the negation is expressed inside a single prompt rather than given as a separate negative prompt.

\paragraph{Negation-aware training.}
Attributing the failure to the scarcity of negation in image-text training data~\cite{negationclip,negbench}, other studies fine-tune CLIP on negated captions~\cite{conclip,negationclip,tngclip,negbench}. In a UMM, however, the language backbone is shared by understanding and generation, and fine-tuning it can degrade its other capabilities~\cite{lmfusion,zhai2024forgetting}; several UMMs keep it frozen for this reason~\cite{metaquery,blip3o}.

\section{Motivation}
\label{sec:suppression}
\label{sec:motivation}
Existing methods for negation remove the negated target~\cite{suppresseot,negate,dero} without analyzing how the negation itself is stored and propagated inside the model. We first show that removing the negated target does not solve the negation failure problem (Sec.~\ref{sec:motivation-suppression}), and then examine how the negated target's representation changes across layers (Sec.~\ref{sec:carrier}), which leads us to trace the negation cue instead (Sec.~\ref{sec:analysis}).

\subsection{Experimental settings}
\label{sec:setup}
\textbf{Models.} We study three open-source UMMs, one from each category explained in Section~\ref{sec:related-umm} (Fig.~\ref{fig:architectures}).
\begin{itemize}
\item \textbf{LANCE-3B (expert-decoupled)}~\cite{lance} uses a Qwen2.5-VL-3B backbone in which text tokens use understanding experts and image tokens generation experts; it denoises Wan2.2 VAE latents with flow matching.
\item \textbf{Show-o2-7B (shared backbone)}~\cite{showo2} processes the prompt with noisy Wan2.1 3D causal VAE latents in a Qwen2.5-7B backbone, whose flow-matching head predicts the velocity at every sampling step.
\item \textbf{Ovis-U1-3B (MLLM-conditioned)}~\cite{ovisu1} reads the prompt once with a Qwen3-1.7B model, whose last two hidden states condition a separate diffusion transformer (6 double- and 12 single-stream blocks) that denoises VAE latents.
\end{itemize}

\noindent\textbf{Datasets.} We use 600 negated prompts generated with GPT-6-Astra for all experiments: 200 scenes, each negated with each of \texttt{not}, \texttt{no}, and \texttt{without}. The negated targets fall into four groups: \emph{Appearance} (color, material, pattern, surface; 100 scenes), \emph{Geometry} (shape, size; 50), \emph{State} (25), and \emph{Object} absence (25). Each negated prompt is paired with an affirmative counterpart that removes only the negation (Table~\ref{tab:dataset-pairs}). For the neuron analysis, we split the scenes into five folds, keeping all prompts of a scene in the same fold; neurons are selected on four folds (\emph{selection prompts}) and evaluated on the remaining fold (\emph{held-out prompts}).

\begin{table}[t]
\centering\footnotesize\setlength{\tabcolsep}{3pt}
\caption{Example pairs from the dataset, one per group. The affirmative counterpart removes only the negation; the negated target is in bold.}
\label{tab:dataset-pairs}
\begin{tabularx}{\linewidth}{l>{\raggedright\arraybackslash}X>{\raggedright\arraybackslash}X}\toprule
Group & Negated & Affirmative\\\midrule
Appearance & An umbrella that is not \textbf{yellow} is on a beach. & An umbrella that is \textbf{yellow} is on a beach.\\
Geometry & A suitcase with no \textbf{cube} shape is beside a hotel bed. & A suitcase with a \textbf{cube} shape is beside a hotel bed.\\
State & A window that is not \textbf{closed} is in a bedroom. & A window that is \textbf{closed} is in a bedroom.\\
Object & A desk without a \textbf{keyboard} is shown in the scene. & A desk with a \textbf{keyboard} is shown in the scene.\\
\bottomrule\end{tabularx}
\end{table}

\subsection{Suppressing the negated target deletes it rather than negating it}
\label{sec:motivation-suppression}
\begin{figure}[t]
\centering
\includegraphics[width=\columnwidth]{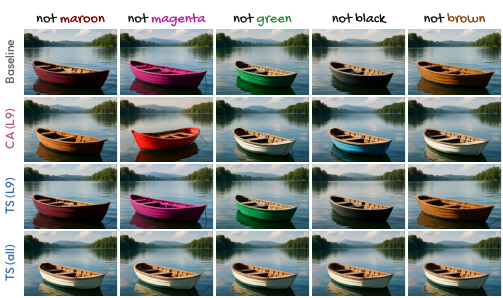}
\caption{\textbf{Suppressing the negated target versus amplifying the negation cue.} LANCE-3B, prompt ``A boat that is not $\langle$color$\rangle$ is floating on a lake.'' CA (cue amplification) multiplies the value vectors of the negation cue by 6, and TS (target suppression) sets those of the negated target to zero, in the conditional branch at every generation step. From top: unmodified generation (Baseline), CA at layer 9 (CA (L9)), TS at layer 9 (TS (L9)), and TS at all 36 layers (TS (all)).}
\label{fig:motivation-boat}
\end{figure}

Prior methods suppress the negated target~\cite{suppresseot,negate,dero}, but removing its information differs from conveying the constraint that it must not appear. In Fig.~\ref{fig:motivation-boat}, we zero the value vectors of the negated target tokens at all 36 layers of LANCE-3B, so that no layer can read the negated target (last row). The negated color disappears, but all prompts collapse to the same cream-colored boat regardless of which color was negated: the model behaves as if the negated target word had never been mentioned, and the result falls back to the prior of the remaining context. Such suppression succeeds only when the context prior already disfavors the negated target.

\subsection{How the negation cue changes the negated target token representation}
\label{sec:carrier}
\label{sec:cue-v-norm}
\label{sec:cue-target-alignment}
\begin{figure}[t]
\centering
\includegraphics[width=0.79\columnwidth]{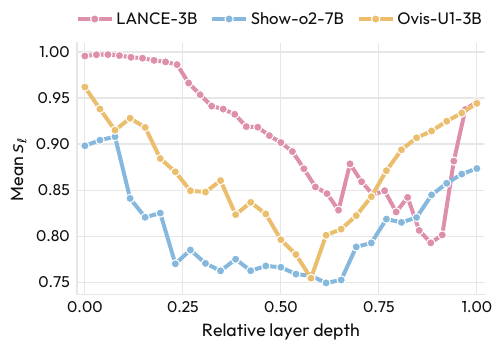}
\caption{\textbf{Average cosine similarity $s_\ell$ of the negated target between negated and affirmative prompts} (Eq.~\ref{eq:target-cosine}), averaged over all 600 prompt pairs and measured in the language backbone of each model. The horizontal axis is the relative layer depth.}
\label{fig:cue-target-alignment}
\end{figure}

The negation cue acts most directly on the negated target, which is the same word in a negated prompt $x^-$ (``a bicycle \emph{without} a basket'') and its affirmative counterpart $x^+$ (``a bicycle with a basket''); any difference between its two representations is thus introduced by the context, chiefly the negation cue. We therefore compare the two at every layer. Let $y_{\ell,j}(x)$ be the residual output of layer $\ell$ at token $j$, and $T(x)$ the positions of the negated target tokens in $x$. We average the residual outputs of the negated target subtokens,
\begin{equation}
 t_\ell(x)=\sum_{j\in T(x)} y_{\ell,j}(x)\,/\,|T(x)|,
\end{equation}
and measure their cosine similarity between the negated and affirmative prompts,
\begin{equation}
 s_\ell=\frac{\langle t_\ell(x^-),\,t_\ell(x^+)\rangle}{\|t_\ell(x^-)\|_2\,\|t_\ell(x^+)\|_2}.
\label{eq:target-cosine}
\end{equation}
Figure~\ref{fig:cue-target-alignment} shows $s_\ell$ averaged over all 600 prompt pairs; a lower $s_\ell$ means that the negation changed the negated target more.

\paragraph{The negation fades in late layers.}
From the early to the middle layers, $s_\ell$ decreases in all three models (Fig.~\ref{fig:cue-target-alignment}): the negation bleeds into the negated target, moving it away from its affirmative counterpart. In the last layers, however, $s_\ell$ rises again and the two representations become similar once more. The negation thus reaches the negated target but is partly washed out before generation. Since the negated target only receives the negation, it cannot tell why the negation fades; we therefore turn to the token that expresses it, the negation cue, and examine how it propagates the negation to the other tokens (Sec.~\ref{sec:analysis}).

\section{Does the Model Read Negation?}
\label{sec:analysis}
We first ask whether the language backbone reads the negation, that is, whether a negation signal exists inside the model once the prompt has been read, and if so, where it is stored.

\subsection{Preliminaries}
\label{sec:prelim}
The language backbone is a stack of layers, each of which writes to a shared residual stream through two modules in turn: causal self-attention and an MLP. Attention is the only module that moves information between token positions, so every later token reads the earlier ones through it, while the MLP stores the features that have arrived at a position in its hidden neurons~\cite{elhage2021,geva2021,meng2022,geva2023}. For token $i$ with residual input $y_i$ at layer $\ell$ (we omit $\ell$ when it is clear), attention computes
\begin{equation}
 r_i=y_i+\sum_{h}W_{O,h}\sum_{j\le i}\alpha_{h,ij}\,v_{h,j},
\label{eq:attention}
\end{equation}
\begin{equation}
 \alpha_{h,ij}=\mathrm{softmax}_j\!\Big(q_{h,i}^{\top}k_{h,j}/\sqrt{d}\Big),
\end{equation}
where $q_{h,i}$, $k_{h,j}$, and $v_{h,j}$ are the query, key, and value vectors of head $h$ computed from the normalized residual stream, $d$ is the head dimension, and for grouped-query attention, the query heads are divided into groups that each share one key--value head. The value vector $v_{h,j}$ is thus the only content that token $j$ passes to token $i$. The MLP then reads $z_i=\mathrm{Norm}(r_i)$ and writes $y_i^{\rm new}=r_i+\mathrm{MLP}(z_i)$, the residual input of the next layer. In all three models, the MLP block uses SwiGLU~\cite{swiglu},
\begin{equation}
 \mathrm{MLP}(z)=W_{\rm down}\big(\mathrm{SiLU}(W_g z+b_g)\odot(W_{\rm up}z)\big),
\end{equation}
and a neuron is a layer--coordinate pair $(\ell,n)$ of the gate projection, written L$\ell$/N$n$ in tables and figures (\eg, L10/N6284 is neuron 6284 of layer 10): LANCE has $36\times11{,}008$ gate neurons, Show-o2 $28\times18{,}944$, and Ovis-U1 $28\times6{,}144$. All indices are zero-based.


\subsection{A few MLP neurons store negation}
\label{sec:cue-matters}
\label{sec:representation}
\begin{table}[t]
\centering\footnotesize\setlength{\tabcolsep}{3.5pt}
\caption{\textbf{Negation-storing neurons (NSNs).} NSNs: count (share of all gate neurons), mean over five folds. Best NSN: the NSN with the highest selection AUC, with the number of folds selecting it. Held-out AUC: AUC of the best NSN on held-out prompts, mean over folds and cues.}
\label{tab:sparsity}
\begin{tabular}{lrcc}\toprule
Model & NSNs (AUC $>0.8$) & Best NSN & Held-out AUC\\\midrule
LANCE-3B & 14 (0.004\%) & L10/N6284 (5/5) & 0.901\\
Show-o2-7B & 2,029 (0.383\%) & L18/N7607 (3/5) & 0.961\\
Ovis-U1-3B & 2,385 (1.386\%) & L3/N1591 (5/5) & 0.966\\
\bottomrule\end{tabular}
\end{table}

\begin{figure}[t]
\centering
\includegraphics[width=\columnwidth]{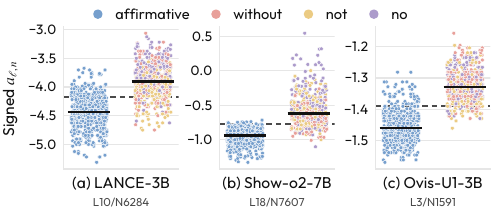}
\caption{\textbf{Activation of the best NSN.} Each point is a prompt: affirmative (left) and negated (right, colored by negation cue). The vertical axis is the gate preactivation, signed so that negated prompts are higher; black bars are medians, and the dashed line is the midpoint of the class means on the selection prompts.}
\label{fig:best-auc}
\end{figure}
\paragraph{Setup.}
We examine the outputs of the MLP gate neurons at the sentence embedding token $e(x)$ (abbreviated as $e$), i.e., the token that immediately follows the user prompt. At this position the model has read the whole prompt, including the negation cue, and has not yet produced image content. We analyze the gate projection \emph{before} SiLU to exclude the effect of the nonlinearity:
\begin{equation}
 a_{\ell,n}(x)=[W_{g,\ell}z_{\ell,e(x)}+b_{g,\ell}]_n.
\label{eq:gate}
\end{equation}
As the evaluation metric, we use the ROC AUC $A_{\ell,n}$ of $a_{\ell,n}$ for separating negated from affirmative prompts, and take $\max(A_{\ell,n},1-A_{\ell,n})$ so that a neuron that is more active for either class counts as separating them. We call this quantity on the selection prompts the \emph{selection AUC}.

\paragraph{Result.}
In all three models, some gate neurons at the sentence embedding token separate negated from affirmative prompts, implying that the backbone stores negation in some individual MLP neurons. We call a gate neuron whose selection AUC exceeds 0.8 a \emph{negation-storing neuron} (NSN). As Fig.~\ref{fig:best-auc} shows, the best NSN of each model (i.e., the one with the highest selection AUC) places negated prompts clearly above affirmative ones. NSNs are few, however. Only a small fraction of all gate neurons are NSNs (Table~\ref{tab:sparsity}), and the best NSN is largely the same across folds (the same neuron in all five folds in LANCE-3B and Ovis-U1-3B and in three of five in Show-o2-7B). Negation information is thus stored in a small set of neurons rather than spread over the whole MLP.

\section{When Does the Negation Cue Write Negation?}
\label{sec:trace-cue}
Section~\ref{sec:analysis} found that negation is stored in the activations of a few MLP neurons at the sentence embedding token. Before these neurons are reached, however, attention has already contextualized the prompt, and the negation cue may have passed its negation information into the other tokens. The MLP neurons alone therefore do not tell us exactly from which token the negation information arrived through attention. Since we want to know when the negation cue contextualizes the prompt and passes on its negation information, we trace each NSN back to the value vectors of the prompt tokens.

\subsection{Tracing NSNs back to value vectors}
\label{sec:tracing}
To see which prompt token most influences an NSN, we backpropagate the neuron's gate preactivation to the value vectors of the prompt tokens in the same layer. The attention weight alone does not tell how much a token contributes~\cite{jain2019attention,kobayashi2020attention}: it only decides how much of each token is taken, while the value vector $v_{h,j}$ is what token $j$ actually passes to the sentence embedding token (Eq.~\ref{eq:attention}). We therefore trace the value vectors, the carriers of each token's information, to see how the negation cue passes on its negation information.

\begin{figure}[t]
\centering
\includegraphics[width=0.99\columnwidth]{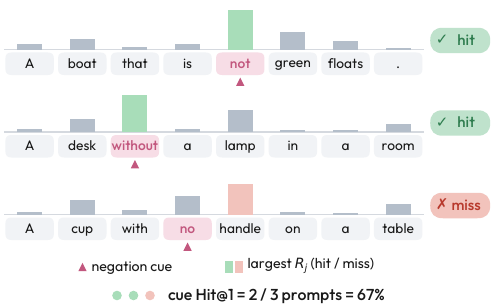}
\caption{\textbf{Cue Hit@1 of a neuron} (illustrative values). For each negated prompt, the bars show the contribution score $R_j$ of every prompt-body token, and $\blacktriangle$ marks the negation cue. The bar with the largest $R_j$ is green if it is the negation cue (hit) and red otherwise (miss). Cue Hit@1 is the fraction of hits, here 2 of 3 prompts.}
\label{fig:cue-hit-schematic}
\end{figure}

\paragraph{Contribution score.}
For the value vector $v_{h,j}$ of prompt token $j$ at head $h$ (Eq.~\ref{eq:attention}), we define the amount of contribution of token $j$ to the NSN $(\ell,n)$, called the contribution score, as
\begin{equation}
 R_j=\Big|\textstyle\sum_h\langle g_{h,j},v_{h,j}\rangle\Big|,\qquad g_{h,j}=\dfrac{\partial a_{\ell,n}}{\partial v_{h,j}}.\label{eq:grad-value}
\end{equation}
For each token, $g_{h,j}$ is the direction that increases the neuron most steeply, and its inner product with $v_{h,j}$ measures how much the value vector that token $j$ actually passes on contributes along that direction. Comparing this score across tokens thus shows which token's value vector moves the neuron the most. The neuron $a_{\ell,n}=w_n^{\top}\mathrm{Norm}(r_e)+\text{const}$, analyzed at the sentence embedding token $e$, where $w_n^{\top}$ is the $n$-th row of $W_{g,\ell}$ (Eq.~\ref{eq:gate}), receives $v_{h,j}$ only through the term $\alpha_{h,ej}W_{O,h}v_{h,j}$ of $r_e$ ($i=e$ in Eq.~\ref{eq:attention}), so the chain rule gives
\begin{equation}
 g_{h,j}=\alpha_{h,ej}\,u_h,\qquad u_h=W_{O,h}^{\top}J^{\top}w_n,\label{eq:grad-factor}
\end{equation}
with $J=\partial\,\mathrm{Norm}(r_e)/\partial r_e$. Note that $u_h$ is shared by all tokens (summed over query heads under grouped-query attention). Hence,
\begin{equation}
 R_j=\Big|\sum_h\underbrace{\alpha_{h,ej}}_{\substack{\text{attention}\\\text{to token }j}}\,\underbrace{\langle u_h,v_{h,j}\rangle}_{\substack{\text{alignment with}\\\text{the neuron's direction}}}\Big|,\label{eq:grad-value-factor}
\end{equation}
which is large only when token $j$ is attended to \emph{and} its value vector points along $u_h$. Because $R_j$ also grows with the norm of the value vector, we additionally report the normalized score $R'_j=R_j/\sqrt{\sum_h\|v_{h,j}\|_2^2}$. We compute $R_j$ for every token of the prompt body, including punctuation and the negated target, and say that a neuron \emph{ranks the negation cue first} in a prompt when the negation cue token has the largest $R_j$ among all tokens of the prompt body. A neuron's \emph{cue Hit@1} is the fraction of negated prompts in which it ranks the negation cue first (Fig.~\ref{fig:cue-hit-schematic}).
\label{sec:localization}

\begin{table}[t]
\centering\footnotesize\setlength{\tabcolsep}{3pt}
\caption{NSNs selected by detection AUC versus by cue Hit@1 (held-out prompts, mean over five folds). Best NSN: the NSN with the highest detection AUC; CRN: the NSN with the highest cue Hit@1. Index: layer/neuron index and the number of folds selecting it. Tokens are ranked by $\|g\|$ (attention only), $R$, or $R'$.}
\label{tab:detector}
\resizebox{0.99\linewidth}{!}{\begin{tabular}{llccccc}\toprule
 & & & & \multicolumn{3}{c}{Cue Hit@1 (\%)}\\\cmidrule(lr){5-7}
Model & Neuron & Index & Det.\ AUC & $\|g\|$ & $R$ & $R'$\\\midrule
LANCE-3B & Best NSN & L10/N6284 (5/5) & 0.901 & 0.0 & 0.3 & 0.0\\
 & CRN & L9/N6424 (5/5) & 0.851 & 12.5 & 100.0 & 99.0\\\midrule
Show-o2-7B & Best NSN & L18/N7607 (3/5) & 0.961 & 0.0 & 7.8 & 5.8\\
 & CRN & L0/N11200 (5/5) & 0.937 & 0.0 & 100.0 & 100.0\\\midrule
Ovis-U1-3B & Best NSN & L3/N1591 (5/5) & 0.966 & 0.0 & 0.0 & 0.0\\
 & CRN & L3/N3337 (5/5) & 0.922 & 0.0 & 96.2 & 92.2\\
\bottomrule\end{tabular}}
\end{table}

\paragraph{The best NSN does not read the negation cue.}
We first trace the best NSN of each model (Table~\ref{tab:sparsity}). Although it separates negated from affirmative prompts well (detection AUC 0.90--0.97), its cue Hit@1 is at most 8\%, close to chance (about 6\%, the average share of negation cue tokens among prompt-body tokens; Table~\ref{tab:detector}, rows ``Best NSN''). The best NSN thus barely depends on the negation cue token itself: it appears to recognize negation only after attention has spread it from the negation cue to other tokens.

\subsection{Tracing back to the negation cue token}
\label{sec:crn}
\begin{figure}[t]
\centering
\includegraphics[width=\columnwidth]{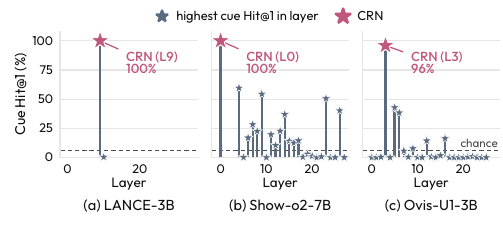}
\caption{\textbf{Cue Hit@1 of NSNs by layer.} For each layer, the highest cue Hit@1 (Sec.~\ref{sec:tracing}) among its NSNs (stars). The large red star marks the CRN of each model (Table~\ref{tab:detector}); the dashed line marks chance (about 6\%; Sec.~\ref{sec:tracing}); layers without an NSN are left empty.}
\label{fig:detector-layers}
\end{figure}
The best NSN receives the negation only after attention has contextualized the prompt, so it cannot tell us when the negation cue writes the negation signal. We want to go further back, before this contextualization, and trace the negation cue itself. We therefore look for NSNs that read the negation directly from the negation cue token: the layers of such neurons show when the negation cue writes the negation signal.

\paragraph{Cue-reading neurons.}
To find such neurons, we select the NSN with the highest cue Hit@1 on four folds as the \emph{cue-reading neuron} (CRN) and evaluate it on the held-out fold (Table~\ref{tab:detector}). The same neuron is selected in all five splits, and it reaches a cue Hit@1 of 100\%, 100\%, and 96.2\% in LANCE-3B, Show-o2-7B, and Ovis-U1-3B (99.0\%, 100\%, and 92.2\% with $R'$). Some NSNs thus read negation directly from the negation cue token.

\paragraph{The negation cue stands out through its value vector.}
Since the contribution score is the attention weight times the alignment of the value vector with the neuron's direction (Eq.~\ref{eq:grad-value-factor}), the CRN might rank the negation cue first simply because the sentence embedding token attends to it strongly. We therefore rank tokens by attention alone using $\|g_j\|$, which differs across tokens only through the attention weight (Eq.~\ref{eq:grad-factor}). This places the negation cue first in only 12.5\%, 0.0\%, and 0.0\% of negated prompts in LANCE-3B, Show-o2-7B, and Ovis-U1-3B (Table~\ref{tab:detector}). The negation cue thus ranks first not because it is attended to most, but because its value vector points in the direction that increases the CRN's activation.

\paragraph{The negation cue writes negation at early layers.}
\label{sec:cue-early}
Fig.~\ref{fig:detector-layers} shows how the CRNs are distributed across layers: for each layer, it plots the highest cue Hit@1 among its NSNs. The CRNs lie mainly in early layers in all three models (layer~9 of 36 in LANCE-3B, layer~0 of 28 in Show-o2-7B, and layer~3 of 28 in Ovis-U1-3B), and cue Hit@1 is much lower in later layers (Fig.~\ref{fig:detector-layers}). The negation cue thus acts as the direct source of the negation signal mainly at early layers, while the NSNs in later layers rely less directly on it and read the negation largely from other tokens.

\section{Does Strengthening the Negation Signal Help?}
\label{sec:cue-amplification}
\label{sec:method}
\begin{figure*}[t]
\centering
\includegraphics[width=0.92\textwidth]{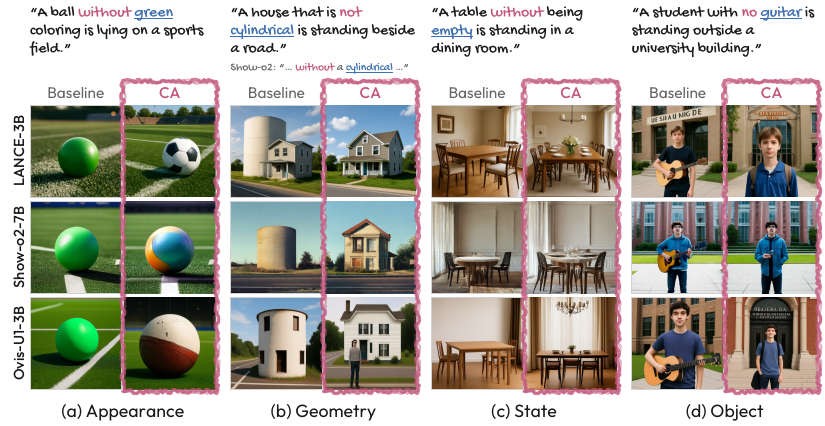}
\caption{\textbf{Successful cue amplification by category.} CA denotes cue amplification. In each pair, the left image is the unmodified baseline and the right image is the cue-amplification result, with the same prompt and initial noise (LANCE-3B: cue V $\times6$ at layer 9; Show-o2-7B: cue V $\times50$ at layer 9; Ovis-U1-3B: cue V $\times100$ at layer 5). The prompt is shown above each column pair, with the negation cue in red and the negated target underlined in blue; for Show-o2-7B, the Geometry example uses the \textit{without} version of the same prompt. Examples show cases where the baseline fails and amplification succeeds in all three models.}
\label{fig:success-cases}
\end{figure*}
In Section~\ref{sec:carrier} (Fig.~\ref{fig:cue-target-alignment}), the negation reaches the negated target but fades again in late layers. Section~\ref{sec:crn} shows that the negation cue writes the negation signal mainly at early layers, through its value vector rather than its attention weight. We therefore ask whether making the negation signal strong enough to survive the later layers helps image generation. There are several ways to do so; one could, for example, find and intervene on the components that weaken the negation in late layers, but they would have to be searched for separately in each model. The most direct handle is the negation cue's value vector itself: we increase it at a single layer $\ell$ of the language backbone. We call this intervention \emph{negation cue amplification}. It is not meant to be the best way to deliver the negation, but a simple test of whether a stronger negation signal helps image generation.

\subsection{Negation cue amplification}
\label{sec:amplification}
At layer $\ell$ of the language backbone, we multiply the value vectors of the negation cue tokens $C(x)$ by a constant $\gamma>1$, leaving queries, keys, and all other tokens untouched. For key--value head $h$,
\begin{equation}
 v'_{\ell,h,j}=\begin{cases}\gamma\, v_{\ell,h,j}, & j\in C(x),\\ v_{\ell,h,j}, & j\notin C(x).\end{cases}
\label{eq:cue-v-scale}
\end{equation}
The method needs no training and no knowledge of the negated target. The scaling is applied only in the conditional branch, at every generation step in LANCE and Show-o2 and once when the condition is built in Ovis-U1 (Fig.~\ref{fig:architectures}). We apply the amplification at a layer at or after the layer where the CRN of each model is found (Table~\ref{tab:detector}): layer 9 with $\gamma=6$ in LANCE-3B (CRN at layer 9), layer 9 with $\gamma=50$ in Show-o2-7B (CRN at layer 0), and layer 5 with $\gamma=100$ in Ovis-U1-3B (CRN at layer 3). These settings are not claimed to be optimal; ablations over other layers and values of $\gamma$ are given in the supplementary material.

\subsection{Results of strengthening the negation cue}
\label{sec:amp-generation}
\label{sec:amp-detector}
\begin{table}[t]
\centering\footnotesize\setlength{\tabcolsep}{2.6pt}
\caption{\textbf{Negation success rate (\%).} 600 negated prompts with three random seeds. Baseline: unmodified generation. Target supp.: the value vectors of the negated target tokens are set to zero. Cue amp.: the value vectors of the negation cue tokens are amplified (Sec.~\ref{sec:amplification}).}
\label{tab:category-success}
\newcommand{\gain}[1]{{\scriptsize\color{red}(+#1)}}
\resizebox{0.99\columnwidth}{!}{\begin{tabular}{llcccccl}\toprule
Model & Method & App. & Geo. & State & Obj. & All\\\midrule
LANCE-3B & Baseline & 57.9 & 30.0 & 41.3 & 53.8 & 48.3&\\
 & Target supp. & 60.6 & 28.9 & 41.3 & 55.1 & 49.6&\\
\rowcolor{gray!15} & Cue amp. & 75.9 & 31.1 & 48.4 & 67.6 & 60.2& \gain{11.9}\\
\midrule
Show-o2-7B & Baseline & 8.2 & 23.8 & 36.0 & 21.3 & 17.2&\\
 & Target supp. & 8.7 & 25.1 & 30.7 & 19.6 & 16.9&\\
\rowcolor{gray!15} & Cue amp. & 40.4 & 26.7 & 44.0 & 36.9 & 37.0& \gain{19.8}\\
\midrule
Ovis-U1-3B & Baseline & 18.6 & 26.0 & 27.6 & 24.9 & 22.3&\\
 & Target supp. & 17.8 & 25.8 & 26.7 & 25.8 & 21.9&\\
\rowcolor{gray!15} & Cue amp. & 74.1 & 28.9 & 48.9 & 74.2 & 59.7& \gain{37.4}\\
\bottomrule\end{tabular}}
\end{table}

\paragraph{Evaluation.}
We compare the baseline, target suppression, which sets the value vectors of the negated target tokens to zero at the same layer (Sec.~\ref{sec:motivation-suppression}), and cue amplification. Each generated image is evaluated by GPT-6-Astra against three criteria: (i) the requested subject and scene remain recognizable, (ii) the negated object or attribute is absent, and (iii) the image does not collapse. It assigns one of three labels: success ($S$) if all three criteria hold, failure ($F$) if any of them is violated, and uncertain ($U$) if the image does not provide enough evidence to decide. We report the success rate $100\,S/(S+F+U)$, so uncertain images count as non-successes (Table~\ref{tab:category-success}).

\paragraph{Results.}
From Table~\ref{tab:category-success} and Fig.~\ref{fig:success-cases}, we observe that increasing the negation cue's value vector helps deliver the negation to the generated image. Cue amplification raises negation success in all three models, most strongly in Ovis-U1-3B, from 22.3\% to 59.7\% (Table~\ref{tab:category-success}). Suppressing the negated target at the same layer, in contrast, leaves negation success essentially unchanged in every model; the third row of Fig.~\ref{fig:motivation-boat} likewise shows that suppressing the negated target at a single layer barely removes the negated content. These results show that strengthening the value vector through which the negation cue writes the negation signal can deliver the negation signal to the generated image, whereas removing the negated target does not. As Fig.~\ref{fig:success-cases} shows, the amplified models omit the negated content while keeping the rest of the scene.

\begin{figure}[t]
\centering
\includegraphics[width=0.99\columnwidth]{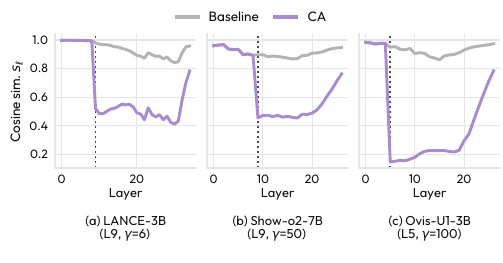}
\caption{\textbf{Cosine similarity of the negated target with and without cue amplification, by layer.} The negated target representation in a negated prompt is compared with that in its affirmative counterpart (Eq.~\ref{eq:target-cosine}), averaged over the 600 prompts, without amplification (Baseline, gray) and with cue amplification (CA, purple), which amplifies the negation cue's value vectors at the layer marked by the dotted line.}
\label{fig:amp-target-cosine}
\end{figure}

\paragraph{Cue amplification leaves more negation in the negated target.}
Does amplification keep the negation from fading? Repeating the measurement of Section~\ref{sec:carrier} with and without amplification (Fig.~\ref{fig:amp-target-cosine}), the cosine similarity drops sharply at the amplified layer and stays far below the unamplified level, so a larger negation signal remains in the target's representation when it reaches the generator. Amplification also strengthens the CRNs themselves (supplementary material).

\section{Conclusion}
We followed the negation cue through the language backbone of three UMMs. Negation is stored in a small set of NSNs at the sentence embedding token, and CRNs localize the negation cue precisely, mostly in early layers, while the negation in the negated target's representation weakens again before generation. Increasing the negation cue's value vector at a single layer strengthens the CRNs and raises negation success in all three models without training, whereas suppressing the negated target does not. These findings suggest that negation in UMMs is read but not delivered strongly enough to the generator, and that handling negation calls for asking not only what to remove but also where the negation is read inside the model and how it is carried to the generator: localizing the negation cue inside the language backbone shows where to intervene, and amplifying it there delivers the negation.

{\small\bibliographystyle{ieeenat_fullname}\bibliography{strings_abbr,main}}
\clearpage
\setcounter{page}{1}
\maketitlesupplementary
\appendix
\setcounter{figure}{0}
\setcounter{table}{0}
\renewcommand{\thetable}{S\arabic{table}}
\renewcommand{\thefigure}{S\arabic{figure}}
\newcommand{\mq}[1]{\texttt{#1}}

\section{Experimental Settings}
\label{sec:supp-settings}
All experiments run on a single NVIDIA RTX PRO 6000 Blackwell GPU (96\,GB). Images are generated for the 600 negated prompts (Sec.~\ref{sec:setup}) with three random seeds for the main results (Sec.~\ref{sec:amp-generation}) and a single seed for the ablation (Sec.~\ref{sec:supp-ablation}). The baseline and the amplified generation of a prompt start from the same initial noise. All three models use their default sampler, which integrates the flow-matching ODE with the Euler method, and their default guidance scales: 4.0 for LANCE-3B, 5.0 for Show-o2-7B, and a text guidance scale of 5.0 for Ovis-U1-3B. In the ablation, Show-o2-7B uses a guidance scale of 7.5 for both the baseline and cue amplification.

\section{Negation in Other MLP Quantities}
\label{sec:supp-mlp}
Sections~\ref{sec:analysis} and~\ref{sec:trace-cue} analyze the \mq{gate} projection before SiLU in the MLP. The MLP offers three other quantities at the sentence embedding token:
\begin{equation}
 \mathrm{MLP}(z)=\overbrace{W_{\rm down}\big(\underbrace{\mathrm{SiLU}(\underbrace{W_g z+b_g}_{\text{\mq{gate}}})\odot\underbrace{W_{\rm up}z}_{\text{\mq{up}}}}_{\text{\mq{act}}}\big)}^{\text{\mq{down}}},
\label{eq:supp-mlp}
\end{equation}
with $\mq{gate},\mq{up},\mq{act}\in\mathbb{R}^{m}$ and $\mq{down}\in\mathbb{R}^{d}$. The sizes are $d=2{,}048$, $m=11{,}008$ for LANCE-3B, $d=3{,}584$, $m=18{,}944$ for Show-o2-7B, and $d=2{,}048$, $m=6{,}144$ for Ovis-U1-3B. We repeat both analyses on each quantity with all other settings unchanged, to test whether the findings depend on the choice of the quantity.

\begin{table}[t]
\centering\footnotesize\setlength{\tabcolsep}{3pt}
\caption{Negation storage in four MLP quantities at the sentence embedding token (Table~\ref{tab:sparsity} repeated). NSNs: count (share of all neurons of the quantity), mean over five folds. Best NSN: the NSN with the highest selection AUC, with the number of folds selecting it. Held-out AUC: AUC of the best NSN on held-out prompts, mean over folds and cues.}
\label{tab:supp-storage}
\resizebox{\linewidth}{!}{\begin{tabular}{llrcc}\toprule
Model & Quantity & NSNs (AUC $>0.8$) & Best NSN & Held-out AUC\\\midrule
\multirow{4}{*}{LANCE-3B} & \mq{gate} & 14 (0.004\%) & L10/N6284 (5/5) & 0.901\\
 & \mq{up} & 2 (0.001\%) & L9/N5413 (5/5) & 0.830\\
 & \mq{act} & 1 (0.000\%) & L9/N5413 (5/5) & 0.854\\
 & \mq{down} & 0 (0.000\%) & L9/N146 (3/5) & 0.728\\
\midrule
\multirow{4}{*}{Show-o2-7B} & \mq{gate} & 2,029 (0.383\%) & L18/N7607 (3/5) & 0.961\\
 & \mq{up} & 1,778 (0.335\%) & L18/N12289 (5/5) & 0.985\\
 & \mq{act} & 1,559 (0.294\%) & L18/N12289 (5/5) & 0.984\\
 & \mq{down} & 177 (0.177\%) & L17/N35 (2/5) & 0.872\\
\midrule
\multirow{4}{*}{Ovis-U1-3B} & \mq{gate} & 2,385 (1.386\%) & L3/N1591 (5/5) & 0.966\\
 & \mq{up} & 2,418 (1.405\%) & L1/N446 (5/5) & 0.963\\
 & \mq{act} & 2,086 (1.212\%) & L1/N446 (2/5) & 0.951\\
 & \mq{down} & 795 (1.386\%) & L17/N913 (4/5) & 0.908\\
\bottomrule\end{tabular}}
\end{table}

\paragraph{Negation-storing neurons (NSNs).}
Like \mq{gate}, \mq{up} and \mq{act} have NSNs in all three models (Table~\ref{tab:supp-storage}). Compared with \mq{gate}, their numbers drop in LANCE-3B (from 14 to 2 and 1) and Show-o2-7B (from 2,029 to 1,778 and 1,559), whereas Ovis-U1-3B keeps a similar number (2,418 and 2,086 versus 2,385). In Show-o2-7B and Ovis-U1-3B, the best NSN separates held-out prompts as similarly well as in \mq{gate}, and in Show-o2-7B the best \mq{up} NSN even exceeds the best \mq{gate} NSN (0.985 versus 0.961); in LANCE-3B it is weaker (0.830 and 0.854 versus 0.901). In LANCE-3B and Show-o2-7B, \mq{up} and \mq{act} share the same best NSN (L9/N5413 and L18/N12289). In \mq{down}, the negation becomes weaker: LANCE-3B has no NSN, Show-o2-7B has 177, Ovis-U1-3B has 795, and the held-out AUC of the best NSN drops to 0.728, 0.872, and 0.908 in LANCE-3B, Show-o2-7B, and Ovis-U1-3B, from 0.901, 0.961, and 0.966 in \mq{gate}.

\begin{table}[t]
\centering\footnotesize\setlength{\tabcolsep}{3pt}
\caption{NSNs selected by detection AUC versus by cue Hit@1 in four MLP quantities (Table~\ref{tab:detector} extended; held-out prompts, mean over five folds). Best NSN: the NSN with the highest detection AUC; CRN: the NSN with the highest cue Hit@1. Index: layer/neuron index and the number of folds selecting it. Tokens are ranked by $\|g\|$ (attention only), $R$, or $R'$.}
\label{tab:supp-detector}
\resizebox{0.99\linewidth}{!}{\begin{tabular}{lllccccc}\toprule
 & & & & & \multicolumn{3}{c}{Cue Hit@1 (\%)}\\\cmidrule(lr){6-8}
Model & Quantity & Neuron & Index & Det.\ AUC & $\|g\|$ & $R$ & $R'$\\\midrule
\multirow{8}{*}{LANCE-3B} & \mq{gate} & Best NSN & L10/N6284 (5/5) & 0.901 & 0.0 & 0.3 & 0.0\\
 &  & CRN & L9/N6424 (5/5) & 0.851 & 12.5 & 100.0 & 99.0\\
\cmidrule(lr){2-8}
 & \mq{up} & Best NSN & L9/N5413 (5/5) & 0.830 & 8.7 & 99.8 & 95.2\\
 &  & CRN & L9/N7472 (3/5) & 0.804 & 3.5 & 99.7 & 98.0\\
\cmidrule(lr){2-8}
 & \mq{act} & Best NSN & L9/N5413 (5/5) & 0.854 & 9.0 & 100.0 & 97.5\\
 &  & CRN & L9/N5413 (5/5) & 0.860 & 9.0 & 100.0 & 97.5\\
\cmidrule(lr){2-8}
 & \mq{down} & Best NSN & L9/N146 (3/5) & 0.728 & 6.2 & 88.3 & 63.0\\
 &  & CRN & L9/N146 (5/5) & 0.740 & 7.7 & 96.5 & 81.7\\
\midrule
\multirow{8}{*}{Show-o2-7B} & \mq{gate} & Best NSN & L18/N7607 (3/5) & 0.961 & 0.0 & 7.8 & 5.8\\
 &  & CRN & L0/N11200 (5/5) & 0.937 & 0.0 & 100.0 & 100.0\\
\cmidrule(lr){2-8}
 & \mq{up} & Best NSN & L18/N12289 (5/5) & 0.985 & 0.0 & 0.0 & 0.0\\
 &  & CRN & L0/N16893 (5/5) & 0.965 & 0.0 & 98.7 & 100.0\\
\cmidrule(lr){2-8}
 & \mq{act} & Best NSN & L18/N12289 (5/5) & 0.984 & 0.0 & 0.0 & 0.0\\
 &  & CRN & L0/N11200 (5/5) & 0.879 & 0.0 & 99.2 & 99.2\\
\cmidrule(lr){2-8}
 & \mq{down} & Best NSN & L17/N35 (2/5) & 0.872 & 0.0 & 0.0 & 0.0\\
 &  & CRN & L5/N213 (3/5) & 0.764 & 0.0 & 19.5 & 2.8\\
\midrule
\multirow{8}{*}{Ovis-U1-3B} & \mq{gate} & Best NSN & L3/N1591 (5/5) & 0.966 & 0.0 & 0.0 & 0.0\\
 &  & CRN & L3/N3337 (5/5) & 0.922 & 0.0 & 96.2 & 92.2\\
\cmidrule(lr){2-8}
 & \mq{up} & Best NSN & L1/N446 (5/5) & 0.963 & 0.0 & 17.2 & 1.0\\
 &  & CRN & L15/N4492 (4/5) & 0.839 & 0.2 & 38.0 & 33.8\\
\cmidrule(lr){2-8}
 & \mq{act} & Best NSN & L6/N5243 (2/5) & 0.951 & 0.0 & 8.2 & 0.3\\
 &  & CRN & L1/N446 (1/5) & 0.758 & 0.0 & 26.7 & 19.0\\
\cmidrule(lr){2-8}
 & \mq{down} & Best NSN & L17/N913 (4/5) & 0.908 & 0.0 & 0.0 & 0.0\\
 &  & CRN & L5/N476 (2/5) & 0.653 & 0.0 & 19.3 & 9.0\\
\bottomrule\end{tabular}}
\end{table}

\paragraph{Cue-reading neurons (CRNs).}
In \mq{up} and \mq{act}, LANCE-3B and Show-o2-7B again have a CRN at the same layer as in \mq{gate} (layer~9 and layer~0, cue Hit@1 of at least 98.7\%), whereas Ovis-U1-3B has none: the best candidates, shown in the CRN rows of Table~\ref{tab:supp-detector}, reach only 38.0\% and 26.7\%. In Show-o2-7B, the CRN of \mq{act} is the same neuron as the \mq{gate} CRN (L0/N11200). In LANCE-3B, the best NSN of \mq{up} and \mq{act} is itself a CRN (99.8\% and 100.0\%), unlike in \mq{gate}, where the best NSN almost never ranks the negation cue first (0.3\%). In \mq{down}, only LANCE-3B keeps a CRN (layer~9, 96.5\%); in Show-o2-7B and Ovis-U1-3B the best candidate reaches about 19\%. In every quantity, ranking tokens by attention alone ($\|g\|$) places the negation cue first in at most 12.5\% of prompts, so, as in \mq{gate}, the negation cue stands out through its value vector. Thus, \mq{gate} is the only quantity with a CRN in all three models.

\section{Cue Amplification Strengthens the Cue-Reading Neurons}
\label{sec:supp-amp-detector}
\begin{figure}[!t]
\centering
\includegraphics[width=\columnwidth]{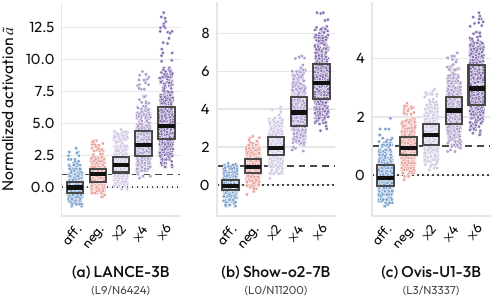}
\caption{\textbf{Cue amplification strengthens the CRNs.} Normalized activation $\tilde a$ of each model's CRN (Table~\ref{tab:detector}) at the sentence embedding token for affirmative prompts (aff.), negated prompts without amplification (neg.), and negated prompts with the negation cue's value vectors scaled by $\gamma=2,4,6$ at the CRN's layer (forward pass only). $\tilde a=0$ (dotted) is the affirmative mean and $\tilde a=1$ (dashed) the mean of negated prompts without amplification. Boxes show the interquartile range, bars the median; 600 affirmative and 600 negated prompts.}
\label{fig:amp-detector}
\end{figure}

In the main paper, we amplify the negation cue's value vectors at a single layer in each model: layer 9 with $\gamma=6$ in LANCE-3B, layer 9 with $\gamma=50$ in Show-o2-7B, and layer 5 with $\gamma=100$ in Ovis-U1-3B (Sec.~\ref{sec:amplification}). Does the intervention actually strengthen the negation that the CRNs read? We scale the negation cue's value vectors by $\gamma\in\{2,4,6\}$ at the layer of each CRN (Table~\ref{tab:detector}) and record the neuron at the sentence embedding token in a forward pass. We report its normalized activation $\tilde a=(a-\mu^+)/(\mu^--\mu^+)$, where $a$ is the neuron's \mq{gate} preactivation and $\mu^+$ and $\mu^-$ are its means over affirmative prompts and over negated prompts without amplification, so that $\tilde a=0$ is the affirmative level and $\tilde a=1$ the level of negated prompts without amplification. In all three models, amplification raises $\tilde a$ above 1, and $\tilde a$ grows with $\gamma$ (Fig.~\ref{fig:amp-detector}). Amplifying the negation cue thus strengthens the negation signal that the CRNs read from it.

\section{Ablation on the Amplified Layer and $\gamma$}
\label{sec:supp-ablation}
\begin{figure*}[t]
\centering
\includegraphics[width=0.85\textwidth]{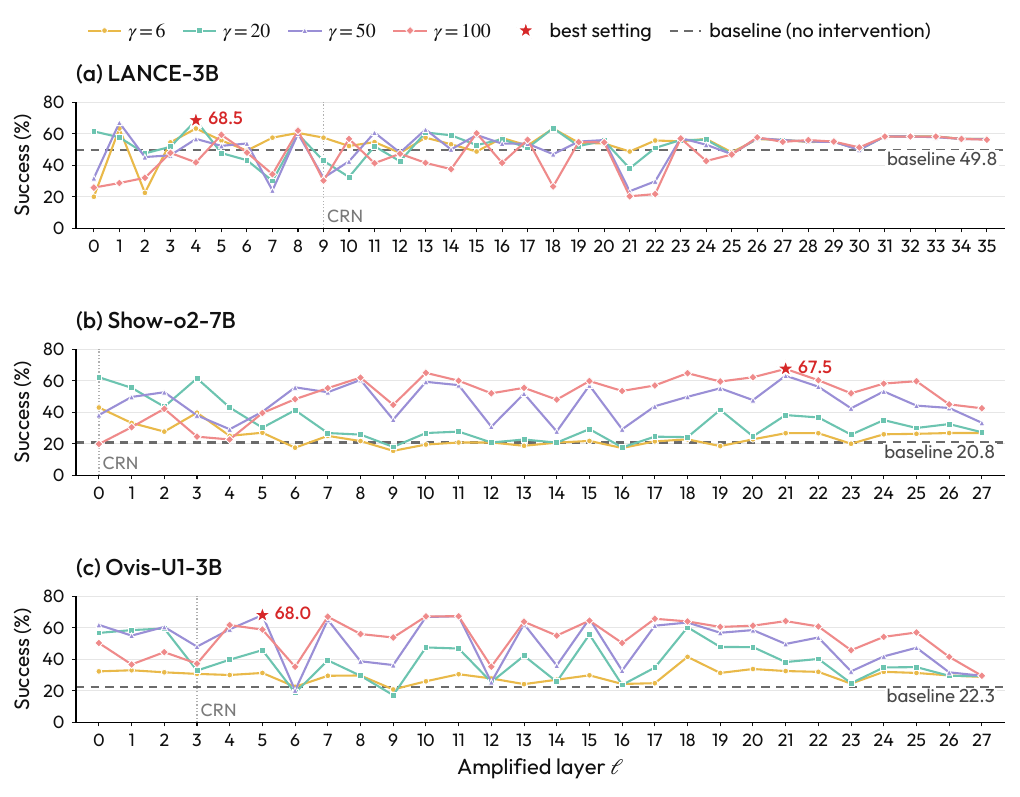}
\caption{Negation success (\%) for each amplified layer $\ell$ and scale $\gamma$. Dashed line: baseline without intervention, with the same generation settings. Dotted vertical line: the layer of the CRN. Red $\bigstar$: the best setting of each model.}
\label{fig:supp-ablation-plot}
\end{figure*}

Fig.~\ref{fig:supp-ablation-plot} varies the amplified layer $\ell$ and the scale $\gamma\in\{6,20,50,100\}$, keeping all other settings as in Sec.~\ref{sec:amplification}. Each setting is evaluated on the 600 negated prompts, using the same criteria as Table~\ref{tab:category-success}.

Cue amplification raises negation success above the baseline at most evaluated layers in all three models, so the improvement is not tied to a single layer. The settings used in the main paper are not the best ones; for example, layer 4 with $\gamma=20$ reaches 68.5\% in LANCE-3B, layer 21 with $\gamma=100$ reaches 67.5\% in Show-o2-7B, and layer 5 with $\gamma=50$ reaches 68.0\% in Ovis-U1-3B. The preferred scale differs across models: in LANCE-3B, a large $\gamma$ lowers success at several layers (\eg, layers 18, 21, and 22 with $\gamma=100$), whereas Show-o2-7B and Ovis-U1-3B generally benefit from a larger $\gamma$.

\begin{figure*}[p]
\centering
\includegraphics[width=\textwidth]{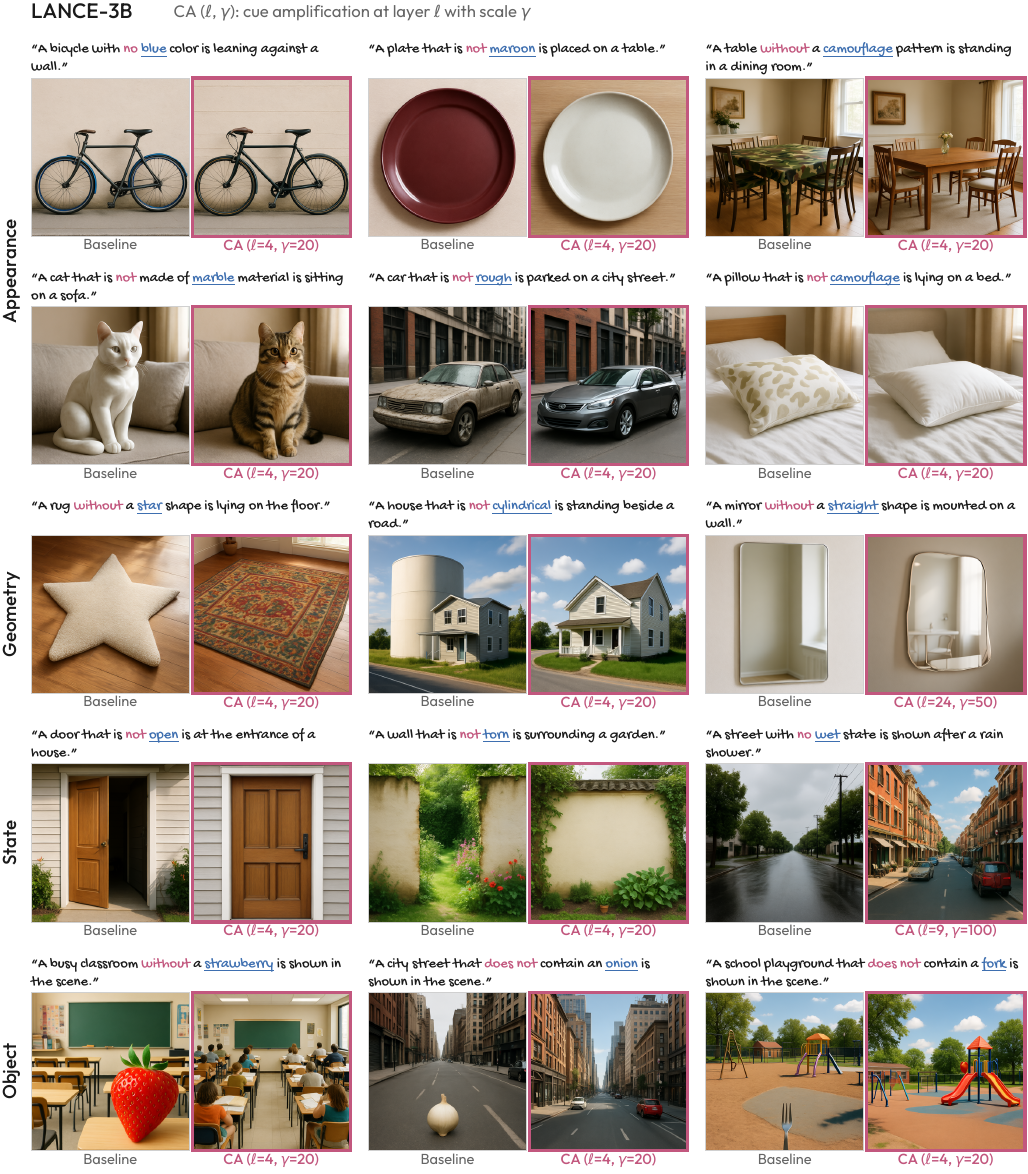}
\caption{\textbf{Success cases of cue amplification in LANCE-3B.} Each pair shows the baseline without intervention and cue amplification (CA) for the same negated prompt and seed; the baseline shows the negated target and CA removes it. CA images come from the ablation in Fig.~\ref{fig:supp-ablation-plot}, and the label under each gives the amplified layer $\ell$ and scale $\gamma$. In each prompt, the negation cue is shown in red and the negated target underlined in blue.}
\label{fig:supp-examples-lance}
\end{figure*}

\begin{figure*}[p]
\centering
\includegraphics[width=\textwidth]{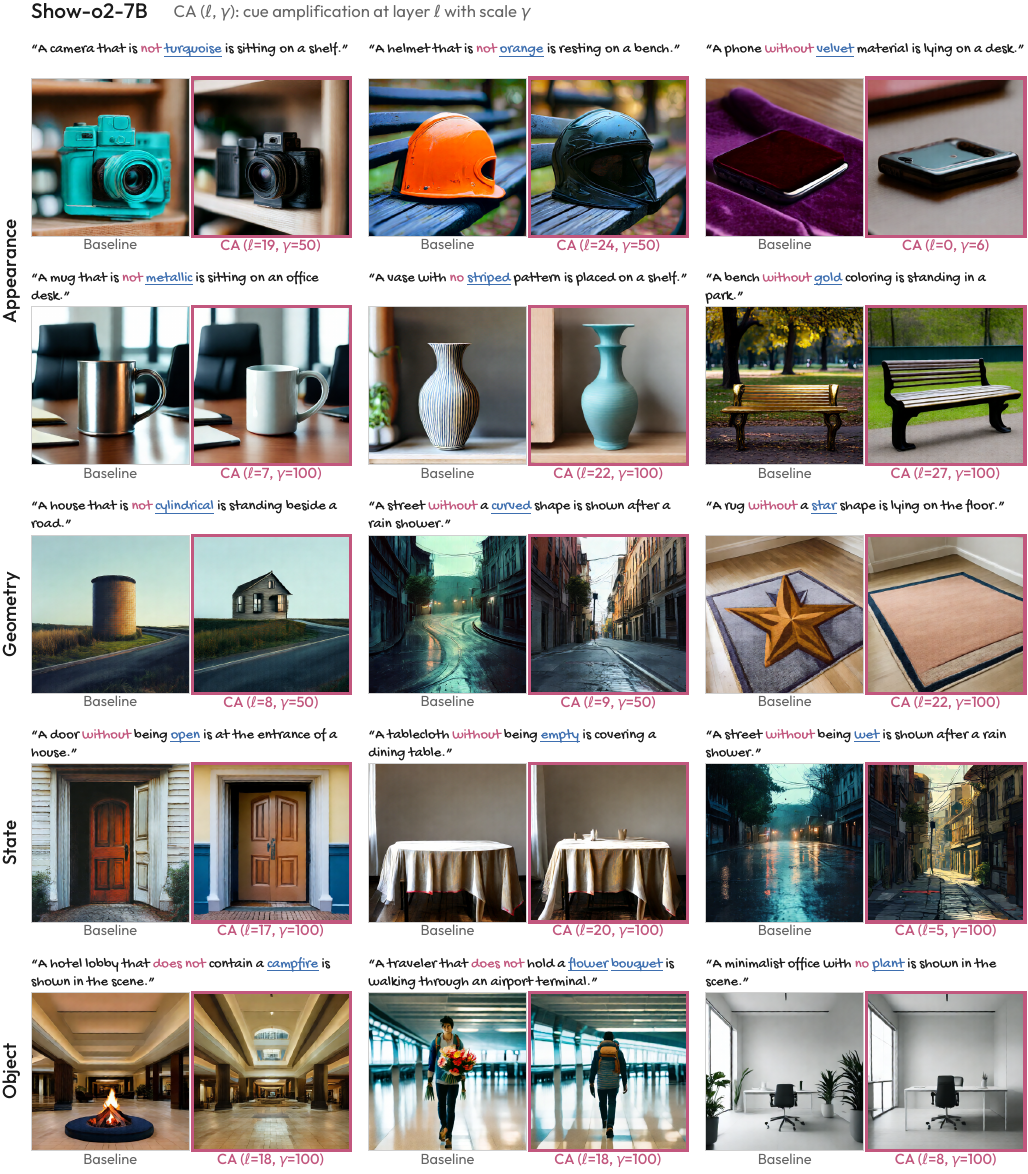}
\caption{\textbf{Success cases of cue amplification in Show-o2-7B.} Same layout as Fig.~\ref{fig:supp-examples-lance}.}
\label{fig:supp-examples-showo2}
\end{figure*}

\begin{figure*}[p]
\centering
\includegraphics[width=\textwidth]{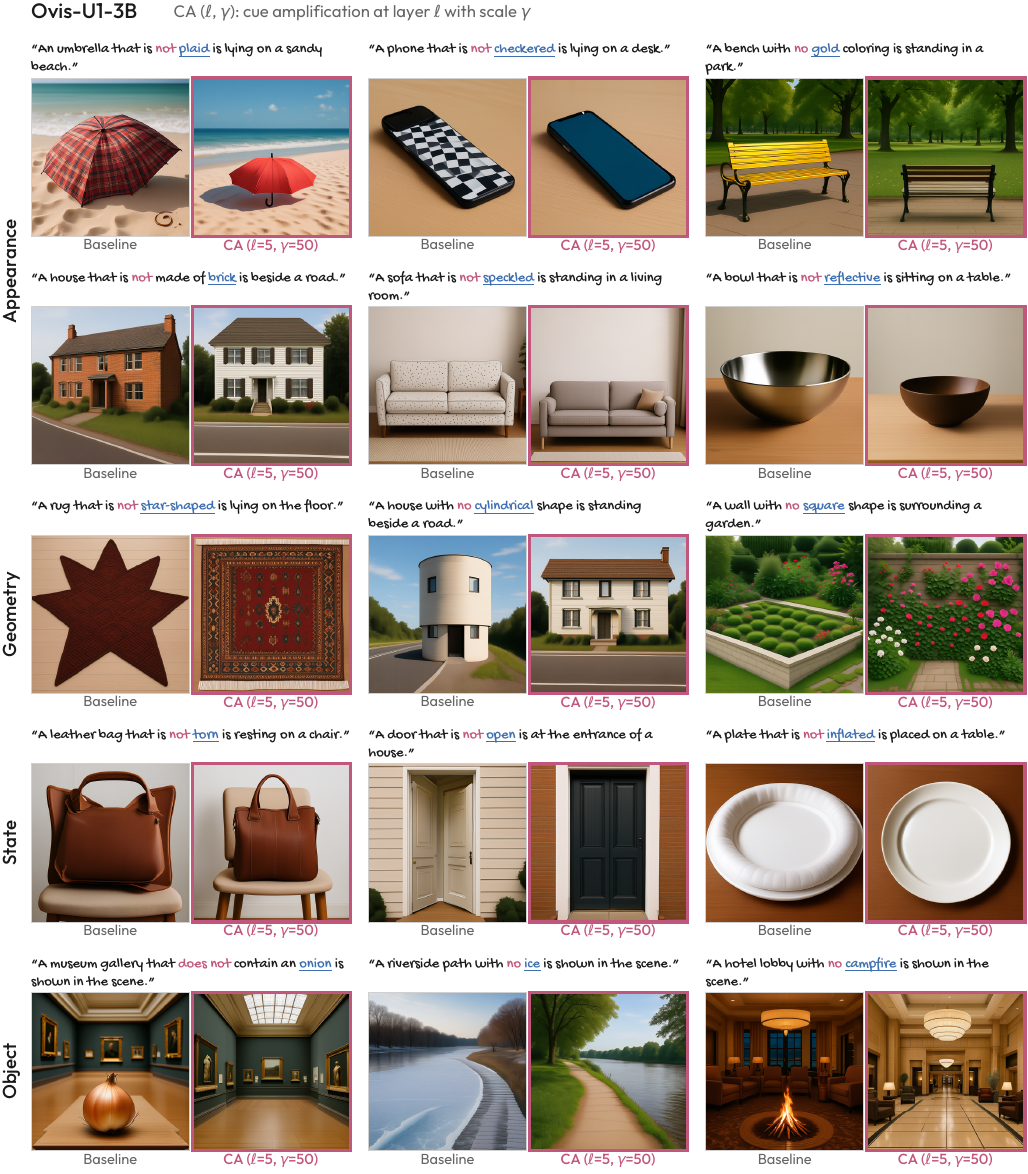}
\caption{\textbf{Success cases of cue amplification in Ovis-U1-3B.} Same layout as Fig.~\ref{fig:supp-examples-lance}.}
\label{fig:supp-examples-ovis}
\end{figure*}

Figs.~\ref{fig:supp-examples-lance}--\ref{fig:supp-examples-ovis} show success cases from this ablation: for each model, three negated prompts per category on which the baseline shows the negated target and cue amplification removes it, with the amplified layer and scale of each example.

\section{Discussion and Limitations}
\label{sec:supp-discussion}

\paragraph{Relation to negation studies in LLMs.}
Negation has also been analyzed inside text-only LLMs~\cite{zhou2026negation,yoon2026factneg}. Both studies examine next-token prediction. Zhou \etal~\cite{zhou2026negation} complete prompts of the form ``X that is not Y is'', \eg, ``An animal that is not an amphibian is a'', with something that is X but not Y (dog rather than frog). Yoon \etal~\cite{yoon2026factneg} insert ``not'' into a factual statement of the form subject--relation--object, \eg, ``Paris (subject) is not the capital of (relation)'', where the model should no longer answer France (object). We instead study prompts for image generation, such as ``A boat that is not maroon is floating on a lake'', inside UMMs, whose LLMs are coupled with an image generator and trained with both text and image-generation objectives.

To find in which layers the negation cue interacts with other tokens, these studies treat attention as a result: they check, layer by layer, whether attention has brought information about the negation cue to other tokens. Zhou \etal~\cite{zhou2026negation} show that the hidden state of the negated phrase (\eg, ``amphibian'') already distinguishes negated prompts from their affirmative counterparts in early layers. Yoon \etal~\cite{yoon2026factneg} block the attention between the negation cue and the relation tokens (\eg, ``is'' and ``the capital of''), which state the relation between the subject and the answer, and find that the final prediction changes most when early layers are blocked. In contrast, we treat attention as a cause. Starting from the MLP neurons that store negation, we trace back through attention to find which prompt token produces their activation. This can point to the negation cue itself, rather than to the other tokens that have received its information. We thus pinpoint the negation cue directly and find that it is read mostly in early layers. To our knowledge, this is the first localization of the negation cue at the level of individual neurons.

The two studies also explain the failure differently. Zhou \etal~\cite{zhou2026negation} find that it comes from late-layer attention heads that promote answers associated with the negated concept (\eg, ``frog'' for ``not an amphibian''), and improve accuracy by disabling these heads so that they no longer move information between tokens. Yoon \etal~\cite{yoon2026factneg} find that negation has to take a long path: it first combines with the relation tokens, then reaches the final position, and only then suppresses the original answer (France for ``Paris is not the capital of''). They analyze this path but do not propose a way to fix the failure. Neither study regards a weak delivery of the negation cue as the cause. In UMMs, having localized the negation cue, we find that the negation signal read from it in early layers fades in later layers. This suggests that the fading is one cause of the failure in image generation, and indeed, strengthening the negation cue improves generation.

\paragraph{Limitations.}
Negation cue amplification requires choosing the amplified layer $\ell$ and the scale $\gamma$ for each model, and we do not provide a way to select them automatically. The preferred setting differs across models (Fig.~\ref{fig:supp-ablation-plot}): in LANCE-3B, a large $\gamma$ lowers success at several layers (\eg, layers 18, 21, and 22 with $\gamma=100$), whereas Show-o2-7B and Ovis-U1-3B generally benefit from a larger $\gamma$. Selecting $\ell$ and $\gamma$ without generating and evaluating images is left for future work.

\twocolumn[{%
\centering
\includegraphics[width=\textwidth]{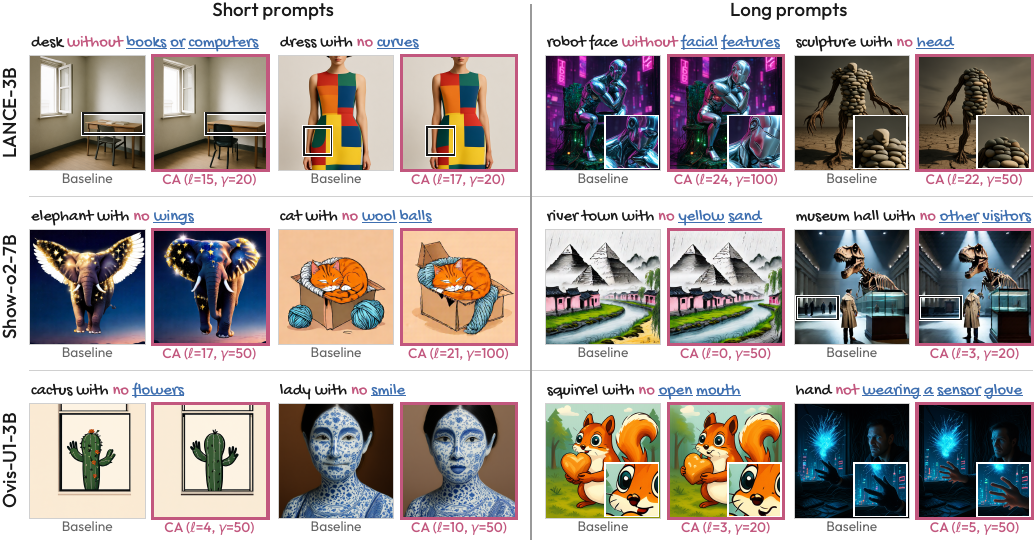}
\captionof{figure}{\textbf{Success cases of cue amplification on UniGenBench++ prompts.} Each pair shows the baseline without intervention and cue amplification (CA) for the same prompt and seed. The two pairs on the left use short prompts and the two pairs on the right use long prompts. Above each pair, a short description of the prompt shows the negation cue in red and the negated target in blue. Black boxes mark where the negated target appears, and white-framed insets show that region enlarged. Full prompts are in Tables~\ref{tab:supp-unigenbench-prompts-short} and~\ref{tab:supp-unigenbench-prompts-long}.}
\label{fig:supp-unigenbench}
\vspace{1.2em}
}]

\section{Cue Amplification on UniGenBench++}
\label{sec:supp-unigenbench}
We also test cue amplification on UniGenBench++.\footnotemark{} From the whole benchmark, we select the prompts labeled with negation that contain exactly one negation cue (\textit{no}, \textit{not}, or \textit{without}), 50 short and 45 long prompts, and generate with the ablation settings (Sec.~\ref{sec:supp-ablation}). With the best $\ell$ and $\gamma$ for each prompt length, cue amplification raises negation success over the baseline in all three models on both lengths (Table~\ref{tab:supp-unigenbench-success}). Fig.~\ref{fig:supp-unigenbench} shows examples where the baseline shows the negated target and cue amplification removes it; Tables~\ref{tab:supp-unigenbench-prompts-short} and~\ref{tab:supp-unigenbench-prompts-long} list their prompts.

\par\medskip\noindent\begin{minipage}{\columnwidth}
\centering
\footnotesize
\setlength{\tabcolsep}{4pt}
\captionof{table}{Negation success rate (\%) on the UniGenBench++ negation prompts (50 short, 45 long). CA (short) and CA (long): cue amplification at the amplified layer $\ell$ and scale $\gamma$ with the highest success on the short and on the long prompts, respectively.}
\label{tab:supp-unigenbench-success}
\begin{tabular}{@{}l l c c c c@{}}
\toprule
Model & Method & $\ell$ / $\gamma$ & Short & Long & All \\
\midrule
\multirow{3}{*}{LANCE-3B} & Baseline & -- & 60.0 & 44.4 & 52.6 \\
 & CA (short) & 17 / 20 & 62.0 & 48.9 & 55.8 \\
 & CA (long) & 23 / 50 & 60.0 & 51.1 & 55.8 \\
\midrule
\multirow{3}{*}{Show-o2-7B} & Baseline & -- & 26.0 & 40.0 & 32.6 \\
 & CA (short) & 21 / 100 & 40.0 & 31.1 & 35.8 \\
 & CA (long) & 0 / 50 & 36.0 & 42.2 & 38.9 \\
\midrule
\multirow{3}{*}{Ovis-U1-3B} & Baseline & -- & 40.0 & 35.6 & 37.9 \\
 & CA (short) & 10 / 50 & 50.0 & 40.0 & 45.3 \\
 & CA (long) & 7 / 100 & 48.0 & 42.2 & 45.3 \\
\bottomrule
\end{tabular}
\end{minipage}\par\medskip

\par\medskip\noindent\begin{minipage}{\columnwidth}
\centering
\footnotesize
\setlength{\tabcolsep}{3pt}
\captionof{table}{The short prompts of each model in Fig.~\ref{fig:supp-unigenbench}. The negation cue is in bold and the negated target is underlined.}
\label{tab:supp-unigenbench-prompts-short}
\begin{tabular}{@{}>{\centering\arraybackslash}m{0.20\columnwidth} m{0.76\columnwidth}@{}}
\toprule
Model & Prompt \\
\midrule
\addlinespace[4pt]
LANCE-3B & Please draw a quiet room with an open window on the left and an empty desk on the right \textbf{without} any \underline{books or computers} on the table. \par\vspace{8pt} A model wore a Bauhaus-style dress with a pattern of geometric color blocks on the dress, but there were \textbf{no} \underline{curves} on the entire dress. \\
\addlinespace[4pt]
\midrule
\addlinespace[4pt]
Show-o2-7B & The huge elephant has \textbf{no} \underline{wings}, but its body is filled with shining stars and slowly floats towards the night sky. \par\vspace{8pt} In the warm healing illustration style, an orange cat is curled up in a carton with wool wrapped around its feet, but there are \textbf{no} \underline{wool balls} next to it. \\
\addlinespace[4pt]
\midrule
\addlinespace[4pt]
Ovis-U1-3B & In a minimalist room, an anthropomorphic cactus is waving out of the window, but \textbf{no} \underline{flowers} are growing on it. \par\vspace{8pt} A lady's skin was like delicate blue and white porcelain, covered with blue patterns, but there was \textbf{no} \underline{smile} on her face. \\
\addlinespace[4pt]
\bottomrule
\end{tabular}
\end{minipage}\par\medskip

\footnotetext{Y.~Wang \etal, ``UniGenBench++: A Unified Semantic Evaluation Benchmark for Text-to-Image Generation,'' arXiv:2510.18701, 2025.}
\begin{table*}[p]
\centering
\footnotesize
\setlength{\tabcolsep}{3pt}
\caption{The long prompts of each model in Fig.~\ref{fig:supp-unigenbench}. The negation cue is in bold and the negated target is underlined.}
\label{tab:supp-unigenbench-prompts-long}
\begin{tabular}{@{}>{\centering\arraybackslash}m{0.10\textwidth} m{0.86\textwidth}@{}}
\toprule
Model & Prompt \\
\midrule
\addlinespace[4pt]
LANCE-3B & In a corner of a cyberpunk city full of neon light pollution, a humanoid robot made entirely of polished chrome alloy is imitating the classic pose of 'The Thinker' sculpture, leaning forward with the back of its hand supporting its chin. It sits on a magnificent throne composed of countless green and blue discarded circuit boards and tangled colorful wires, with some LED lights on the circuit boards still flickering in the dimness. The robot's face is a complete smooth metal surface \textbf{without} any \underline{facial features}, coldly reflecting the surrounding purple neon lights. \par\vspace{8pt} On a barren, cracked land, stands a surrealist anthropomorphic sculpture. The sculpture's torso is meticulously stacked with smooth pebbles of varying sizes and colors, seamlessly joined together. Its limbs, on the other hand, are composed of dry, gnarled, dark brown tree roots, which twist to form the shape of arms and legs, with the ends forking like fingers. The sculpture has \textbf{no} \underline{head}, and under an eerie low-angle light, it casts a long, distorted shadow on the ground. \\
\addlinespace[4pt]
\midrule
\addlinespace[4pt]
Show-o2-7B & Using the techniques of traditional Chinese ink wash painting, skillfully integrate the majestic Egyptian pyramids into a misty and rainy Jiangnan water town. The outlines of the pyramids are sketched with vigorous dark ink, while their bodies are rendered with varying shades of light ink, revealing the mottled texture of ancient stone. The base of the pyramids is surrounded by lush green grass and damp moss, next to a winding clear river. The riverbank is dotted with a few quaint residences with pink walls and black tiles, and weeping willows swaying gently in the wind. In the distance, mountains are faintly visible in the vaporous mist, and there is absolutely \textbf{no} trace of \underline{yellow sand} in the picture. \par\vspace{8pt} In a grand and empty museum hall, a giant Tyrannosaurus rex skeleton casts dramatic shadows under the spotlights. Beneath the skeleton, a detective wearing a classic beige vintage trench coat stands alone in front of a glass display case, observing intently. There are \textbf{no} \underline{other visitors} in the hall, and the atmosphere is silent and mysterious. A dissonant detail is that he is wearing a modern digital electronic watch on his wrist, the faint glow from its screen creating a stark contrast with the retro atmosphere. The entire scene is filled with the texture of a suspense film. \\
\addlinespace[4pt]
\midrule
\addlinespace[4pt]
Ovis-U1-3B & A whimsical and cute cartoon-style illustration. In the center of the frame is a squirrel with a fluffy, large tail. Its entire body has glossy warm-brown fur, with only its belly being snow-white. It is squatting on a mossy forest clearing, solemnly holding a huge, clearly textured, light-brown, heart-shaped nut with its two front paws. The squirrel's head is tilted to one side in confusion, its large, jewel-like black eyes are filled with puzzlement, its mouth is tightly closed, with absolutely \textbf{no} \underline{intention of opening it to eat}, as if it is pondering this peculiar gift. \par\vspace{8pt} In a dim room full of futuristic technology, the walls and desk are covered with messy wires, and outside the window is the neon nightscape of a cyberpunk city. A man is intently extending his right hand, which is \textbf{not} \underline{wearing a sensor glove}, trying to touch a holographic projection suspended in mid-air. This blue projection is extremely unstable, flickering and distorting violently, with its edges continuously breaking down into pixelated digital noise and fine electric arcs. The light from the projection clearly illuminates the tense expression on his face. \\
\addlinespace[4pt]
\bottomrule
\end{tabular}
\end{table*}

\end{document}